%% file: main.tex
\documentclass[10pt]{article}
\usepackage[accepted]{rlj}
\coverPageAuthor{Dhruv Singh Kushwaha, Zoleikha Abdollahi Biron\\[4pt]{\normalfont\normalsize Preprint, under review}}
\usepackage{amssymb,amsthm,graphicx,booktabs,tikz}
\usepackage[ruled,vlined]{algorithm2e}
\usetikzlibrary{arrows.meta,positioning,fit,backgrounds}
\input{tables/numbers}

\input{tables/numbers_rlj}
\input{tables/numbers_heldout}

\newcommand{\sat}{\mathrm{sat}}
\newcommand{\clip}{\mathrm{clip}}
\newcommand{\MCAQ}{MCAQ}
\newcommand{\FBAQ}{FBAQ}
\newtheorem{proposition}{Proposition}
\newtheorem{assumption}{Assumption}
\newtheorem{corollary}{Corollary}
\theoremstyle{remark}
\newtheorem{remark}{Remark}
\title{Model Completed Anchored Q Iteration: Value Iteration on a Learned Local Model for Input Constrained Control}
\setrunningtitle{Model Completed Anchored Q Iteration}
\author{Dhruv Singh Kushwaha\textsuperscript{1}, Zoleikha Abdollahi Biron\textsuperscript{2}}
\emails{}
\affiliations{\textsuperscript{1}Department of Electrical and Computer Engineering, University of Florida, Gainesville, FL, USA\\\textsuperscript{2}Department of Electrical and Computer Engineering, Clemson University, Clemson, SC, USA}
\summary{Value iteration on a learned model is a natural way to stabilize a low dimensional nonlinear plant with bounded inputs and a wrong nominal linearization, but on a grid it can fail near the equilibrium. This work proposes model completed anchored Q iteration (MCAQ), an LQR anchored averager completed by learned model targets, with three corrections near the equilibrium. MCAQ captures on average at least \NMinDeterministic{} of the starts on nine deterministic tasks, but its handoff check is not a certificate, and process noise remains a failure case.}
\contribution{We formulate MCAQ, a family of LQR anchored averagers in which a pseudocount $\kappa\in[0,\infty]$ mixes empirical Bellman targets with one learned model target per coefficient, and show that every fitting call is a $\gamma$ contraction for any frozen model.}{Positive averagers make fitted value iteration a contraction \citep{gordon1995stable}, and model based averagers and value expansion use learned models \citep{jong2007model,feinberg2018model}.}
\contribution{We show that multilinear interpolation of a quadratic value has an error that is first order near the equilibrium, where the value is second order, and remove it by evaluating the anchor exactly there. At $\kappa=\infty$ this raises capture under friction from \NAEInfFriction{} to 1.000.}{Variable resolution grids refine interpolation where the value is hard to represent \citep{munos2002variable}. The identity is elementary, the effect is one of precision near the capture radius, and at $\kappa=10$ it is at most \NAEKtenMaxAbs{}.}
\contribution{We combine certainty equivalent reanchoring with a handoff to the saturated LQR gain in an ellipsoid checked on the learned model, and state when this gives practical capture on the plant. Without reanchoring capture falls from 1.000 to \NMfourNoReanchor{} when the nominal LQR gain destabilizes the plant, and without the handoff from \NCartFull{} to \NCartPlain{} on a cart pole.}{Certainty equivalent LQR and terminal controllers in MPC are established \citep{mania2019certainty,chen1998quasi}. Both target failures seen on development seeds of these tasks, and our sampled check fails on the dead zone plant.}
\contribution{We compare with an anchored averager without a model, SAC, LQR and NMPC on ten settings from three plant families, and on a magnetic levitation plant held out and frozen before any run, where MCAQ captures \NHOMcaq{} against at most \NHOBaselineMax{}. Value iteration on the learned model alone ($\kappa=\infty$) shows no significant difference from $\kappa=10$.}{Learned models are standard in MPC and model based RL \citep{hewing2020learning,janner2019trust}. Eight settings share a pendulum, the components do not separate on the held out plant, and no superiority over tuned RL or MPC is claimed.}
\begin{document}
\makeCover
\maketitle
\begin{abstract}
Value iteration on a model learned from at most 20{,}000 transitions is a natural route to stabilizing a low dimensional nonlinear plant with bounded inputs, but on a grid of state nodes and input levels it can fail near the equilibrium. We study model completed anchored Q iteration (MCAQ), which fits the residual of a discounted LQR action value and gives every coefficient one Bellman target from a locally weighted input affine model, mixed with empirical targets through a pseudocount $\kappa$; every fitting call is a contraction. First, we show that interpolating a quadratic value adds an error that is first order near the equilibrium, where the value is second order; with model targets alone, evaluating the anchor exactly raises capture under Coulomb friction from \NAEInfFriction{} to 1.000. Second, rebuilding the anchor from the learned linearization raises capture from \NMfourNoReanchor{} to 1.000 when the nominal LQR gain destabilizes the plant. Third, handing control to the saturated LQR gain in an ellipsoid checked on the learned model raises it from \NCartPlain{} to \NCartFull{} on a cart pole. With 20{,}000 transitions MCAQ captures on average at least \NMinDeterministic{} of the starts on nine deterministic tasks, against at most \NVdpFB{} for an anchored averager without a model and \NSACMax{} for SAC, and value iteration on the learned model alone shows no significant difference from $\kappa=10$. On a magnetic levitation plant held out and frozen before any run, MCAQ captures \NHOMcaq{} against at most \NHOBaselineMax{} for every baseline, although its components do not separate there. Under process noise capture remains \NNoiseFull{}, and the decrease check is sampled on the learned model, not proved for the plant.
\end{abstract}

\section{Introduction}\label{sec:intro}

Learning a stabilizing controller from data is attractive when the plant is nonlinear, the inputs are limited, and the available model is only approximately right. Safe reinforcement learning (RL) offers several routes to such controllers, from Lyapunov and barrier constraints to learned models with certified regions, as surveyed by \citet{brunke2022safe} and in our review \citep{kushwaha2025review}. Our earlier work constrains actor critic policies with Lyapunov conditions learned from a Koopman model \citep{kushwaha2026lyapunov}. For low dimensional plants this paper asks a narrower question: \emph{how can an action value be learned from at most 20{,}000 transitions, accurately near the equilibrium, without losing the stability of the learning procedure itself?}

Fitted Q iteration with positive averagers answers the stability part of this question. When every fitted value is a convex combination of targets, each fitting sweep is a contraction in the sup norm and the iteration converges for any fixed dataset \citep{gordon1995stable,ernst2005tree}. Anchoring the action value on the discounted LQR solution $Q_L$ of a nominal linear model adds the accuracy part near the equilibrium. The learner then fits only a residual on a grid of state nodes and input levels, shrunk toward zero where the anchor is trusted. We call this learner, with a state baseline frozen within each fitting call, the frozen baseline averager (\FBAQ{}). It shares the anchor, grid, budget and exploration of our method, so we use it as the main baseline, and we also report the saturated LQR gain of the nominal model.

Answering the accuracy part required us to revisit three parts of the anchored averager. We call the result \emph{model completed anchored Q iteration} (\MCAQ{}).\footnote{The code, which reruns the study and regenerates every table and figure from the stored results, will be released publicly upon acceptance.}

\paragraph{The targets:} Coefficients far from the visited states have little or no data. \MCAQ{} learns an input affine residual model from the same transitions and gives every coefficient one model Bellman target, mixed with the empirical targets through a pseudocount $\kappa$, and every fitting call stays a $\gamma$ contraction. Near the equilibrium, interpolating the quadratic anchor adds an error that is first order where the anchor is second order, so model successors there are evaluated with the anchor exact. With model targets alone ($\kappa=\infty$) this raises capture under friction from \NAEInfFriction{} to 1.000. In our experiments the model end suffices: $\kappa=\infty$ shows no significant paired difference from $\kappa=10$ and trains about \NKinfTrainRatio{} times faster.

\paragraph{The anchor:} A wrong nominal model makes the anchor wrong where it is trusted most, and at our fourth mismatch level its LQR gain destabilizes the plant. Rebuilding the anchor from the linearization of the learned model after every data refresh raises capture there from \NMfourNoReanchor{} to 1.000.

\paragraph{The handoff:} The greedy policy of the completed averager can bring trajectories close to the equilibrium without settling them, as on our cart pole. Handing control to the saturated LQR gain inside an ellipsoid whose decrease is checked on the learned model raises capture there from \NCartPlain{} to \NCartFull{}. The check is sampled on the learned model, so it is not a certificate.

Compared with model based averagers \citep{jong2007model} and value expansion \citep{feinberg2018model,buckman2018sample}, our model targets complete an LQR anchored residual, one per coefficient with an explicit pseudocount.

\paragraph{Contributions:}
\begin{enumerate}
  \item A family of LQR anchored averagers indexed by a pseudocount $\kappa\in[0,\infty]$, from the anchored averager without a model ($\kappa=0$) to value iteration on a learned local model ($\kappa=\infty$), in which every fitting call is a $\gamma$ contraction (Sections~\ref{sec:method} and~\ref{sec:theory}).
  \item An exact expression for the interpolation error of a quadratic value near the equilibrium, its removal by anchor exact evaluation, and the conditions under which the handoff gives practical capture on the plant (Section~\ref{sec:theory}).
  \item A paired evaluation on ten settings from three plant families against \FBAQ{}, SAC, LQR and four NMPC variants, including NMPC on the same learned model, which reports both where the method works and where it does not: process noise, the sampled check, and the exponential grid (Section~\ref{sec:results}).
  \item A held out evaluation on magnetic levitation, a plant family that played no role in the development, with its protocol frozen before any run (Section~\ref{sec:results}).
\end{enumerate}

\section{Related Work}\label{sec:related}

\paragraph{Averagers and fitted value iteration:}
Positive averagers make approximate dynamic programming a contraction \citep{gordon1995stable,ernst2005tree}, variable resolution grids refine the interpolation where the value is hard to represent \citep{munos2002variable}, and error bounds for fitted value iteration depend on how well the class represents the Bellman image on the sampling distribution \citep{munos2008finite}. Offline RL restricts the minimization to supported actions \citep{kumar2019stabilizing,liu2020provably}; our work instead fills unsupported coefficients with learned model targets, and removes the interpolation bias near the equilibrium by evaluating the anchor exactly rather than by refining the grid.

\paragraph{Model based value targets:}
Early pendulum control used locally weighted models \citep{atkeson1997control}, local linear models generate Q targets in deep RL \citep{gu2016continuous}, Dyna adds simulated transitions to model free updates \citep{sutton1990integrated}, averagers on a learned model equal exact planning in a finite model built from data \citep{jong2007model}, and model based value expansion uses short model rollouts in the target \citep{feinberg2018model,buckman2018sample}. Value expansion and model based policy optimization \citep{janner2019trust} use neural network models, and PILCO a Gaussian process \citep{deisenroth2011pilco}; our work uses a locally weighted linear model \citep{atkeson1997locally} and one model target per averager coefficient, so the mixing weight is an explicit pseudocount.

\paragraph{Learning based and dual mode MPC:}
Learning based MPC corrects a nominal model with data under bounded model error \citep{aswani2013provably,hewing2020learning}, and dual mode MPC switches to a local linear controller inside a terminal set \citep{michalska1993robust,chen1998quasi,rawlings2017model}. Certainty equivalent LQR from identified models is efficient for linear systems \citep{dean2020sample,mania2019certainty}, as in self tuning regulators \citep{astrom1995adaptive}, and Q learning for LQR goes back to \citet{bradtke1994adaptive}. Our reanchoring and handoff play these roles for a learned action value rather than a receding horizon optimizer.

\paragraph{Regions of attraction and residual learning:}
Safe model based RL expands a certified region with a Gaussian process model \citep{berkenkamp2017safe}, LQR trees verify funnels \citep{tedrake2010lqr}, neural networks learn Lyapunov functions and their regions \citep{richards2018lyapunov,chang2019neural}, and residual policy learning corrects a fixed controller \citep{silver2018residual,johannink2019residual}. LQR augmented neural networks approximate optimal regulators \citep{nakamura2021qrnet}, and the optimal swing up value is nonsmooth away from the equilibrium \citep{han2024nonsmooth}. Learned policies have embedded an LQR gain near the equilibrium \citep{fernandez2020deep}, or been switched to a local LQR \citep{gillen2020combining,piccinelli2026passive} or to a stabilizing fallback \citep{lu2022safe}. Our handoff differs in that its region is checked on the learned model that completes the value, and in that it settles a learned greedy policy; the check is sampled, not sound (Section~\ref{sec:theory}).

\section{Setting and Background}\label{sec:setup}

\paragraph{Plant and cost:} We consider a discrete time plant
\begin{equation}
  x_{t+1}=f\big(x_t,\sat(u_t)\big)
  \label{eq:plant}
\end{equation}
where $x_t\in\mathbb{R}^n$ is the state, $u_t\in\mathbb{R}$ is the input, $\sat$ clips the input to $\mathcal{U}=[-\bar u,\bar u]$, and $f(0,0)=0$. The stage cost is $c(x,u)=x^\top Qx+Ru^2$ with $Q\succ0$ and $R>0$, and the discount is $\gamma=0.99$. A state that leaves the box $\|x\|_\infty\le\bar x$ has escaped. The prior knowledge is the cost, the input bound, the equilibrium, and a nominal linearization $(A_0,B_0)$ at the origin, which may be wrong. Two task specific exceptions are stated in Section~\ref{sec:method}: on the cart pole a shrinkage radius is calibrated by rollouts on the nominal nonlinear model, which there is the plant, and on the noise task the noise aware gain uses the known noise variance.

\paragraph{Data and capture:} The learner collects $N=20{,}000$ transitions $(x_i,u_i,c_i,x_i^+)$ in 20 rounds of 1{,}000. Performance is measured by \emph{capture}: the share of starts, drawn uniformly from a box $\mathcal{X}_0$, whose closed loop trajectory of 400 steps stays in the ball $\|x\|_2\le0.05$ during its last 51 states. We also report the undiscounted cost over the same 400 steps.

\paragraph{LQR anchor:} For a stabilizable pair $(A,B)$, let $\Pi_\gamma$ and $K$ be the solution and gain of the discounted Riccati equation. The anchor is the action value of this controller on the linear model
\begin{equation}
  Q_L(x,u)=c(x,u)+\gamma\,(Ax+Bu)^\top \Pi_\gamma\,(Ax+Bu)
  \label{eq:anchor}
\end{equation}
whose curvature in the input is $h_L=2(R+\gamma B^\top \Pi_\gamma B)$. For $P\succ0$ we write $V_P(x)=x^\top Px$, $\|x\|_P=V_P(x)^{1/2}$, and $\mathcal{E}_a=\{x:V_P(x)\le a\}$.

\section{Model Completed Anchored Q Iteration}\label{sec:method}

\input{figures/pipeline}

Figure~\ref{fig:pipeline} summarizes \MCAQ{}, and Algorithm~\ref{alg:mcaq} in Appendix~\ref{app:implementation} lists one training run.

\paragraph{Anchored averager:}
Let $\{\psi_j\}_{j=1}^J$ be the multilinear tent functions of a regular state grid with nodes $\xi_j$ and spacing $h$, and let $\{\eta_k\}_{k=1}^{n_u}$ be the hat functions of $n_u$ equally spaced input levels $u_1<\dots<u_{n_u}$ that span $\mathcal{U}$. Both families are nonnegative and sum to one. Outside a state grid axis the residual interpolation clamps that coordinate to its nearest endpoint; the quadratic anchor is evaluated at the original state. The action value is
\begin{equation}
  Q_\theta(x,u)=Q_L(x,u)+\sum_{j,k}\psi_j(x)\,\eta_k(u)\,\theta_{jk}
  \label{eq:class}
\end{equation}
and $V_\theta(x)=\min_{u\in\mathcal{U}}Q_\theta(x,u)$ is computed exactly, since $Q_\theta(x,\cdot)$ is a quadratic plus a piecewise linear function of $u$. Each transition gives the target
\begin{equation}
  y_i=\clip_{[0,\bar V]}\big(c_i+\gamma V_\theta(x_i^+)\big)
  \label{eq:target}
\end{equation}
or $y_i=c_i+\gamma\bar V$ if $x_i^+$ escaped. With weights $w_{ijk}=\psi_j(x_i)\eta_k(u_i)$, masses $W_{jk}=\sum_iw_{ijk}$, and a shrinkage $\lambda_j=\lambda_0\min(r^2/\|\xi_j\|_2^2,10^3)$ that is largest near the origin (the ratio is capped at $10^3$ at the origin), the residual fit without a model is the averager $\theta_{jk}=\sum_iw_{ijk}(y_i-Q_L(x_i,u_i))/(W_{jk}+\lambda_j)$.

\paragraph{Learned model completion:}
The residual dynamics are modeled as input affine,
\begin{equation}
  \hat f(x,u)=A_0x+B_0u+d_0(x)+d_1(x)\,u
  \label{eq:model}
\end{equation}
where $d_0$ and $d_1$ are fitted by locally weighted linear regression on the observed residuals $x_i^+-A_0x_i-B_0u_i$ \citep{atkeson1997locally}. The 48 nearest training states of a query are weighted by a Gaussian kernel with adaptive bandwidth, and a small ridge shrinks the local slopes toward zero. For every coefficient we form one synthetic target at its own node and level,
\begin{equation}
  \tilde y_{jk}=\clip_{[0,\bar V]}\big(c(\xi_j,u_k)+\gamma\,\tilde V_\theta(s_{jk})\big),\qquad s_{jk}=\hat f(\xi_j,u_k)
  \label{eq:syn}
\end{equation}
with $\tilde y_{jk}=c(\xi_j,u_k)+\gamma\bar V$ if $s_{jk}$ escapes, and mix both kinds of targets in one averager:
\begin{equation}
  \theta_{jk}=\frac{\sum_iw_{ijk}\big(y_i-Q_L(x_i,u_i)\big)+\kappa\big(\tilde y_{jk}-Q_L(\xi_j,u_k)\big)}{W_{jk}+\kappa+\lambda_j}
  \label{eq:mixed}
\end{equation}
The pseudocount $\kappa$ sets how many transitions one model target is worth. Empirical data dominate where $W_{jk}\gg\kappa$, and the model fills coefficients with little or no mass. The case $\kappa=0$ recovers the anchored averager, and $\kappa\to\infty$ is value iteration on the learned model at the grid nodes. The $N$ transitions are the only plant queries of the learner, except that on the cart pole a shrinkage radius shared by both learners is calibrated once by rollouts of the saturated LQR gain on the nominal nonlinear model, which there is the plant (Appendix~\ref{app:implementation}).

\paragraph{Anchor exact targets near the equilibrium:}
The value at a model successor can be evaluated by interpolating the nodal values, $\tilde V_\theta(s)=\sum_{j'}\psi_{j'}(s)V_\theta(\xi_{j'})$, which reuses the $J$ nodal minimizations. This standard scheme, cheaper than exact evaluation by a factor $n_u$ in minimizations, also interpolates the quadratic anchor, with an error first order in the distance to the equilibrium where the quadratic is second order (Proposition~\ref{prop:bias}). For successors with $\|s\|_\infty\le r_h$ we therefore use $\tilde V_\theta(s)=V_\theta(s)$, which keeps $Q_L$ exact and interpolates only the residual. We use $r_h=4h$.

\paragraph{Learned reanchoring:}
After every data refresh, the anchor \eqref{eq:anchor} is rebuilt from the linearization of the learned model at the origin,
\begin{equation}
  \hat A=A_0+\frac{\partial d_0}{\partial x}(0),\qquad \hat B=B_0+d_1(0)
  \label{eq:reanchor}
\end{equation}
with the Jacobian computed by central differences of step $0.05$. The gain $K$, the anchor $Q_L$ and its values at the data and at the nodes are recomputed from $(\hat A,\hat B)$. This is certainty equivalent LQR on the learned model \citep{mania2019certainty}. Without it, a wrong $(A_0,B_0)$ owns the region near the equilibrium, where the shrinkage $\lambda_j$ is largest.

\paragraph{Terminal handoff:}
At deployment the policy is
\begin{equation}
  \pi(x)=\begin{cases}\sat(-Kx) & \text{if } V_P(x)\le \beta \\ \arg\min_{u\in\mathcal{U}}Q_\theta(x,u) & \text{otherwise}\end{cases}
  \label{eq:handoff}
\end{equation}
where the learned closed loop $\hat A-\hat BK$ must have spectral radius below one. If it does not, the implementation sets $\beta=0$, disabling the handoff away from the origin. Otherwise $K$ is the reanchored gain and $P\succ0$ solves the Lyapunov equation $(\hat A-\hat BK)^\top P(\hat A-\hat BK)-P=-(Q+RK^\top K)$. Let $q_{\mathrm{lin}}<1$ be the decrease rate of $V_P$ on the linear closed loop and $q=(1+q_{\mathrm{lin}})/2$. The level $\beta$ is the largest level found by a bisection on a logarithmic scale, capped so that $\mathcal{E}_\beta$ lies in the start box, for which
\begin{equation}
  V_P\big(\hat f_0(x,\sat(-Kx))\big)\le q\,V_P(x)\quad\text{for all sampled } x\in\mathcal{E}_\beta \text{ with } V_P(x)\ge \beta_{\mathrm{in}}
  \label{eq:check}
\end{equation}
where $\hat f_0(x,u)=\hat f(x,u)-\hat f(0,0)$ removes the intercept of the model at the known equilibrium, and $\beta_{\mathrm{in}}=r_{\mathrm{in}}^2\lambda_{\min}(P)$ with $r_{\mathrm{in}}=0.025$, so that $\mathcal{E}_{\beta_{\mathrm{in}}}$ lies in the ball of radius $0.025$. We use 4{,}000 samples, one quarter of them on the boundary. The check is a practical one: the local model is not resolved more finely than $r_{\mathrm{in}}$, so no decrease is required inside $\mathcal{E}_{\beta_{\mathrm{in}}}$. If no level passes, $\beta=\beta_{\mathrm{in}}$ and the handoff acts only in the unchecked inner set. The handoff is stateless, so the policy switches back to the greedy input if the state leaves $\mathcal{E}_\beta$.

\paragraph{Noise aware gain:}
Under process noise of known variance only, $K$ in \eqref{eq:handoff} is replaced by a gain chosen beforehand from a grid for its simulated probability of staying in the capture ball on the nominal linear model, and $P$ and $\beta$ are recomputed for it.

\section{What the Construction Guarantees}\label{sec:theory}

Propositions~\ref{prop:contraction} and~\ref{prop:bias} hold exactly; Proposition~\ref{prop:capture} and Corollary~\ref{cor:model} give capture only under conditions our sampled check does not establish. Concise proofs follow each result; Appendix~\ref{app:proofs} expands them.

The first result follows the classical averager argument \citep{gordon1995stable}: the composed map has nonnegative weights that sum to at most one, and the minimization over inputs is nonexpansive.

\begin{proposition}[Per Call Contraction]\label{prop:contraction}
Fix the data, the learned model, the anchor, the permitted input segments, and $\kappa\in[0,\infty]$. Let $T$ map $\theta$ to the right side of \eqref{eq:mixed}, with $y_i$ from \eqref{eq:target} and $\tilde y_{jk}$ from \eqref{eq:syn}, with a fixed choice of interpolated or anchor exact value for each successor; for $\kappa=\infty$, $T$ sets $\theta_{jk}=\tilde y_{jk}-Q_L(\xi_j,u_k)$ and the shrinkage vanishes. Then $\|T\theta-T\theta'\|_\infty\le\gamma\|\theta-\theta'\|_\infty$, so $T$ has a unique fixed point and the inner loop of Algorithm~\ref{alg:mcaq} converges to it geometrically.
\end{proposition}

\begin{proof}
Let $\delta=\|\theta-\theta'\|_\infty$. Positivity and partition of unity give $|Q_\theta-Q_{\theta'}|\le\delta$ pointwise. Taking a minimum over a fixed set of inputs, interpolating nodal minima, and clipping are nonexpansive, so both kinds of targets differ by at most $\gamma\delta$; escaped targets are constant. For finite $\kappa$, each fitted coefficient therefore differs by at most $\gamma\delta(W_{jk}+\kappa)/(W_{jk}+\kappa+\lambda_j)\le\gamma\delta$. At $\kappa=\infty$ only the synthetic target remains and satisfies the same bound. Banach's theorem gives the fixed point and geometric convergence.
\end{proof}
Model error changes the fixed point, not the convergence; the outer loop over rounds is not covered.

The next result explains why the interpolated successor value needs a correction near the equilibrium.

\begin{proposition}[Interpolation Bias near the Equilibrium]\label{prop:bias}
Let the grid have spacing $h$ and a node at the origin, let $g(x)=x^\top Sx$ with $S\succeq0$, and let $I_hg$ be its multilinear interpolant. For $x$ in a grid cell with lower corner $a$ and local coordinates $\tau_i=(x_i-a_i)/h\in[0,1]$,
\begin{equation}
  I_hg(x)-g(x)=h^2\sum_{i=1}^nS_{ii}\,\tau_i(1-\tau_i)
  \label{eq:bias}
\end{equation}
In particular, in the cell $[0,h]^n$ the interpolant is $g(x)+\sum_iS_{ii}x_i(h-x_i)$, which for $S\succ0$ grows linearly in $\|x\|$ near the origin while $g$ grows quadratically.
\end{proposition}

\begin{proof}
Multilinear interpolation reproduces the cross terms $x_ix_j$ exactly, and each $x_i^2$ has the one dimensional error $h^2\tau_i(1-\tau_i)$, which gives \eqref{eq:bias}.\end{proof}
The linear growth matters because the greedy input near the origin is decided by value differences between successors within a few cells of the origin: the term in \eqref{eq:bias} makes the interpolated anchor grow linearly away from the origin instead of quadratically. Evaluating $V_\theta(s)$ directly keeps the quadratic anchor exact. Proposition~\ref{prop:bias} concerns a quadratic function; the residual and input minimization need not leave $V_\theta$ quadratic or second order at the origin. Its effect on capture is therefore assessed empirically (Section~\ref{sec:results}): without the correction at $\kappa=\infty$, failed trajectories settle between \NAEOffsetLo{} and \NAEOffsetHi{} from the equilibrium, below the spacing $h=0.125$ but just above the capture radius.

The last two results concern the handoff. Let $g_K(x)=f(x,\sat(-Kx))$ denote the plant under the saturated gain.

\begin{assumption}[Practical Decrease on the Plant]\label{as:decrease}
There are $0<\beta_{\mathrm{in}}<\beta$, $q\in(0,1)$ and $L\ge1$ with $L^2\beta_{\mathrm{in}}\le \beta$ such that $V_P(g_K(x))\le q\,V_P(x)$ for all $x$ with $\beta_{\mathrm{in}}<V_P(x)\le \beta$, and $V_P(g_K(x))\le L^2V_P(x)$ for all $x\in\mathcal{E}_{\beta_{\mathrm{in}}}$.
\end{assumption}

\begin{proposition}[Practical Capture after Entry]\label{prop:capture}
Suppose Assumption~\ref{as:decrease} holds and let $\bar\beta=L^2\beta_{\mathrm{in}}$. If a trajectory of the plant under the policy \eqref{eq:handoff} satisfies $V_P(x_{t_0})\le \beta$, then $V_P(x_t)\le \beta$ for all $t\ge t_0$, and $V_P(x_t)\le\bar\beta$ for all $t\ge t_0+\lceil\log(\beta_{\mathrm{in}}/\beta)/\log q\rceil$. That is, after entry the state remains in $\mathcal{E}_\beta$ and reaches the ball of radius $(\bar\beta/\lambda_{\min}(P))^{1/2}$ in a bounded number of steps.
\end{proposition}

\begin{proof}[Proof of Proposition~\ref{prop:capture}]
Above $\beta_{\mathrm{in}}$, the next value contracts by $q$; below it, the next value is at most $\bar\beta\le\beta$. These two cases prove invariance of both $\mathcal E_\beta$ and $\mathcal E_{\bar\beta}$. If the trajectory has not entered the inner set by $m$ steps, its value is at most $q^m\beta$. Taking $m=\lceil\log(\beta_{\mathrm{in}}/\beta)/\log q\rceil$ proves entry and the claimed bound. Finally $\|x\|_2^2\le V_P(x)/\lambda_{\min}(P)$.
\end{proof}

With $r_{\mathrm{in}}=0.025$, the final ball lies within the capture radius $0.05$ whenever $L\le2$, and a start is captured if this bound is reached by step 349. The check \eqref{eq:check} tests the decrease part of Assumption~\ref{as:decrease} on the learned model. The following corollary transfers it to the plant under a uniform bound on the model error.

\begin{corollary}[From Model Error to Decrease on the Plant]\label{cor:model}
Let $\hat g_K(x)=\hat f_0\big(x,\sat(-Kx)\big)$ denote the learned model under the saturated gain, and suppose that $\|\hat g_K(x)\|_P\le\sqrt{q}\,\|x\|_P$ for all $x$ with $\beta_{\mathrm{in}}<V_P(x)\le \beta$, and that $\|g_K(x)-\hat g_K(x)\|_P\le\varepsilon$ for all $x\in\mathcal{E}_\beta$. Then for every $q'\in(q,1)$ the plant satisfies $V_P(g_K(x))\le q'V_P(x)$ for all $x$ with $\beta'_{\mathrm{in}}<V_P(x)\le \beta$, where $\beta'_{\mathrm{in}}=\max\big(\beta_{\mathrm{in}},\,\varepsilon^2/(\sqrt{q'}-\sqrt{q})^2\big)$.
\end{corollary}

\begin{proof}[Proof of Corollary~\ref{cor:model}]
The triangle inequality gives $\|g_K(x)\|_P\le\sqrt q\|x\|_P+\varepsilon<\sqrt{q'}\|x\|_P$ whenever $V_P(x)>\beta'_{\mathrm{in}}$. Squaring proves annular decrease.
\end{proof}
Proposition~\ref{prop:capture} is the honest content of the handoff. It is conditional on a decrease on the plant that our check only samples on the learned model, on an inner growth bound, and on entry into $\mathcal{E}_\beta$, and the corollary alone does not supply the inner region growth bound of Assumption~\ref{as:decrease}, guarantee entry, or guarantee $\beta'_{\mathrm{in}}<\beta$.

\begin{remark}[What is not claimed]
Two conditions of Corollary~\ref{cor:model} are not established by our procedure: the check \eqref{eq:check} uses finitely many samples, and no uniform bound $\varepsilon$ on $\mathcal{E}_\beta$ is available, since an empirical error threshold covers about 99\% of visited pairs (\NDeadzoneCoverage{} on the dead zone), between \NCoverInSupportLo{} and \NCoverInSupportHi{} of nodes inside the data support, and about 3\% of nodes far from the data (Appendix~\ref{app:envelope}). Proposition~\ref{prop:capture} is therefore not a certificate. A post hoc check on the true plant finds a decrease rate of at most \NPlantQmax{} on every task with a nonempty region except the dead zone, where $V_P$ grows by up to a factor \NPlantDZGrowth{} in all \NPlantDZRuns{} runs, yet capture stays high (Appendix~\ref{app:envelope}). Outside the dead zone the decrease rate on the plant exceeds the rate $q$ required on the model in \NPlantAboveQ{} of \NPlantNonemptyOther{} runs, by at most \NPlantMaxExcess{}, while Assumption~\ref{as:decrease} holds at the sampled states with $L^2\le\NPlantLtwoMax{}$.
\end{remark}

\section{Experimental Setup}\label{sec:experiments}

\paragraph{Tasks:}
The pendulum has $\ddot\vartheta=(g/l)\sin\vartheta-b\dot\vartheta+u/(ml^2)$ with $g=9.81$, $l=m=1$, $b=0.5$, semi implicit Euler steps of $0.05$, $\bar u=0.7\,mgl$ (below the torque needed to hold the pendulum horizontal), $Q=\mathrm{diag}(1,0.1)$, $R=0.01$, starts in $[-1.5,1.5]\times[-3,3]$ and $\bar x=6$. Three conditions change the pendulum while the anchor is built from the nominal pendulum: Coulomb friction of magnitude $0.5$ smoothed by $\tanh(\dot\vartheta/0.05)$, an input dead zone of $10\%$ of $\bar u$, and process noise of standard deviation $0.02$ on the angular velocity. The nominal pendulum and the Van der Pol oscillator ($\bar u=0.8$, starts in $[-2.5,2.5]^2$) are anchored on their own linearizations. Four mismatch levels keep the true pendulum and give the learner a wrong nominal model: M1 ($b=0.1$), M2 ($b=0$), M3 ($b=0.1$, $m=1.3$), and M4 (input gain $5$). At M4 the nominal LQR gain gives the true linearization a spectral radius of \NRhoMfour{}, so the nominal anchor destabilizes the plant. The three state cart pole has state (pole angle, angular velocity, cart velocity) and the cart acceleration as input. Appendix~\ref{app:implementation} gives the remaining task parameters.

\paragraph{Learners:}
Both learners use the same anchor, budget, exploration and evaluation. The two dimensional grids have spacing $h=0.125$ on $[-4,4]\times[-8,8]$ ($[-4,4]^2$ for Van der Pol) and 21 input levels, with $\lambda_0=0.1$ and $r=0.5$. The cart pole grid has $h=0.25$ on $[-4,4]\times[-8,8]\times[-6,6]$ and 21 levels, about $2.2$ million coefficients. \MCAQ{} uses $\kappa=10$ and $r_h=4h$ on every task. \FBAQ{} is the same anchored averager with a state baseline frozen within each fitting call and support restricted minimization, and no model. Appendix~\ref{app:implementation} lists the remaining settings.

\paragraph{Baselines with a model:}
On the mismatch levels we compare with nonlinear MPC of horizon 60 on the nominal model, an offset free variant, an adaptive variant that estimates the parameters of $\dot\omega=a\sin\vartheta-b\omega+ku$ by recursive least squares (forgetting factor $0.995$), and NMPC on the model learned in each \MCAQ{} run. The adaptive variant knows a model structure that \MCAQ{} does not. Every MPC is reset at each start; all but the learned NMPC use no training data and take terminal cost and initial guess from the nominal linearization. All run on 64 fixed uniform starts, on which \MCAQ{} is also evaluated; NMPC with the true model captures \NTrueNMPC{}. SAC \citep{haarnoja2018soft,raffin2021stable} runs with default hyperparameters on the same plants, budget, episodes and starts, and with 100{,}000 transitions on the nominal pendulum.

\paragraph{Protocol and statistics:}
The main two dimensional study uses seeds 900 to 919; cart pole and retrained ablations use 900 to 909. The method, the main study (\MCAQ{}, \FBAQ{} and the four component ablations) and its analysis were fixed before any run on the evaluation seeds; the $\kappa=0$ and $\kappa=\infty$ arms, all other baselines, the budget study, the plant check and the timing were added afterwards. The components were identified on separate development seeds (Appendix~\ref{app:history}). All methods share 256 uniform evaluation starts. Differences are paired by seed, with 95\% percentile bootstrap intervals over seeds (10{,}000 resamples) and one sided Wilcoxon signed rank tests (two sided for $\kappa=\infty$), Holm corrected within each family. Ties within $10^{-12}$ are dropped, and a comparison with only ties gets $p=1$. The bootstrap intervals, not the tests, describe the size of each effect; they condition on the fixed starts and, under noise, on one disturbance stream. Lack of significance is not evidence of equivalence. Appendix~\ref{app:uncertainty} gives intervals for every arm.

\paragraph{Training and selection details:}
Exploration adds Gaussian input noise of standard deviation $\bar u/4$, selects a random input level with probability 0.1, and uses episodes of at most 200 steps; Appendix~\ref{app:implementation} gives the fitting and regression settings. These settings and the components were fixed on development seeds before the main evaluation, not tuned per task; the retained record shows no systematic search and no equal tuning effort across baselines. SAC uses library defaults, so its results characterize that configuration only. The cart pole calibration of Section~\ref{sec:method} uses 3{,}375 rollouts of up to 400 steps; both learners share it, and it is not counted in $N$. The noise aware gain uses the known noise variance.

\section{Results}\label{sec:results}

\paragraph{Main comparison:} Table~\ref{tab:main} summarizes capture and cost on all ten tasks, and Figure~\ref{fig:capture} in Appendix~\ref{app:implementation} shows every seed; capture at 1{,}000 steps differs by at most \NCapThousandGap{} for the deployed policy of every task and arm.

\begin{table}[t]
\centering\small
\caption{Mean capture at 400 steps (worst seed in parentheses) and paired difference with 95\% bootstrap interval; 20 seeds per two dimensional task, 10 on the cart pole; on the noise task \MCAQ{} uses the noise aware gain. Bold: interval above zero and Holm corrected one sided Wilcoxon $p<0.05$ over the ten tasks. $^\ddagger$Without model completion ($\kappa=0$) and model only ($\kappa=\infty$), 10 seeds, added later. $^\S$SAC, same transition budget, 10 seeds; it uses no nominal model, so M1 to M4 repeat the nominal pendulum runs. $^\ast$Saturated LQR, nominal/learned linearization. $^\P$Cost over 400 steps, \MCAQ{}/\FBAQ{}.}
\label{tab:main}
\footnotesize\setlength{\tabcolsep}{3.5pt}
\resizebox{\textwidth}{!}{\input{tables/tab_main}}
\end{table}

\paragraph{Model targets fill thin data:}
On the nominal pendulum, Coulomb friction and the input dead zone, \MCAQ{} captures on average between \NFrictionFull{} and 1.000 of the starts, with no seed below \NThreeMcaqWorst{}, against between \NThreeFbaqLo{} and \NThreeFbaqHi{} for \FBAQ{} (Table~\ref{tab:main}). The cost falls from more than 1{,}000 to between \NThreeCostLo{} and \NThreeCostHi{}. Removing the model targets ($\kappa=0$, which also removes the action support they provide) while keeping reanchoring and the handoff lowers capture to at most \NKzeroMax{} on every deterministic task, a significant loss on all \NModelTargetsOf{} (means in Table~\ref{tab:main}; one sided Wilcoxon, Holm over the nine tasks). This learner lacks the frozen state baseline of \FBAQ{} and, like the averager without it on development seeds, is weaker than \FBAQ{} except at M4 and on the cart pole. On friction and the dead zone reanchoring may contribute as well, since there the nominal anchor is not the linearization of the plant. On friction the checked region is essentially empty (median level $\NFrictionRegion$), so capture comes from the learner alone. Van der Pol is the only task without a significant improvement: \FBAQ{} already captures \NVdpFB{}, and the interval of the difference \NVdpDiff{} reaches zero. The model targets do the work where the data are thin.

\begin{table}[t]
\centering\small
\caption{Mismatch levels on an identical set of 64 starts. $\rho(A{-}BK_{\mathrm{nom}})$: spectral radius of the true linearization under the nominal LQR gain. \MCAQ{}: 20 seeds (10 without reanchoring). $^\ast$Saturated LQR of the learned linearization. $^\dagger$NMPC on the model of each \MCAQ{} run.}
\label{tab:mismatch}
\resizebox{\textwidth}{!}{\input{tables/tab_mismatch}}
\end{table}

\paragraph{Reanchoring corrects a destabilizing anchor:}
Table~\ref{tab:mismatch} compares the learners with four MPC variants. On M1 and M2 the nominal and offset free MPC capture only \NNominalMPCMoneMtwo{} of the starts, while adaptive NMPC and \MCAQ{} capture all of them. At M4, adaptive NMPC, which restarts its estimate from the nominal parameters at every start, captures \NAdaptiveMfour{}. \MCAQ{} captures every start in all 20 seeds. NMPC on the model of each run also captures every start, so the learned model carries the correction. It takes \NTimeNMPCCompiled{}~ms per step when compiled with CasADi and IPOPT (\NTimeNMPC{}~ms in SciPy) against \NTimeMCAQ{}~ms for \MCAQ{} (medians over \NTimeSteps{} steps from five seeds and four starts on one thread, with 95th percentiles \NTimeNMPCCompiledPninetyfive{} and \NTimeMCAQPninetyfive{}~ms; Appendix~\ref{app:implementation}). The comparison excludes the offline training of \MCAQ{} (one to two minutes per two dimensional run), and the learned NMPC uses the data of each \MCAQ{} run. Without reanchoring \MCAQ{} captures \NMfourNoReanchor{} of the 256 starts, so reanchoring, which changes the anchor, the handoff gain and the data collected, corrects it. No capture difference was observed on M1 to M3, where the nominal gain already stabilizes the linearized plant.

\paragraph{The handoff settles the greedy policy:}
On the cart pole \MCAQ{} captures \NCartFull{} with the handoff and \NCartPlain{} without it, against \NCartFB{} for \FBAQ{} and \NCartLQR{} for the saturated nominal LQR gain. The two learners fail differently: \FBAQ{} escapes in \NCartFBEscapes{} of \NCartFBRollouts{} rollouts, its failed starts ending between \NCartFBTailLo{} and \NCartFBTailHi{} from the origin, while the greedy policy of \MCAQ{} stops between \NCartGreedyTailLo{} and \NCartGreedyTailHi{} from it (median per seed) without settling. The cause is not isolated, and the coarser grid is one candidate. At $\kappa=10$ in two dimensions the handoff changes almost nothing, because there the greedy policy already settles; at $\kappa=\infty$ it is needed on the cart pole as well (\NCartInfGreedy{} without it).

\begin{table}[t]
\centering\small
\caption{Paired ablations on the targeted tasks (mean capture at 400 steps). Handoff and noise aware gain: same policies without the component; the others are retrained; $n=10$ uses the first ten seeds. Holm over the first six and over the three $\kappa=\infty$ anchor exact tests; the $\kappa=\infty$ reanchoring test is single. The four $\kappa=\infty$ rows were added after the main study.}
\label{tab:ablation}
\resizebox{\textwidth}{!}{\input{tables/tab_ablation}}
\end{table}

\paragraph{Other baselines and data efficiency:}
Saturated LQR on the learned linearization keeps the learned model but drops the action value; it captures at most \NLearnedLQRMax{} on the two dimensional tasks (\NLearnedLQRMfour{} at M4 on the 256 starts), so the action value supplies the swing up. SAC with the same budget captures at most \NSACMax{}; with 100{,}000 transitions on the nominal pendulum, \NSACBig{} (between \NSACBigMin{} and \NSACBigMax{} across seeds) at cost \NSACBigCost{}. On the four tasks of the budget study (Table~\ref{tab:budget}, Appendix~\ref{app:uncertainty}), \MCAQ{} captures at least \NBudgetMcaqMintwok{} with 2{,}000 transitions (M4 mean \NBudgetMfourTwok{}, 95\% interval $[\NBudgetMfourTwokLo{},\NBudgetMfourTwokHi{}]$) and every evaluated start with 5{,}000; \FBAQ{} with 10{,}000 at most \NBudgetFbaqMaxonezerok{}.

\paragraph{Are the empirical targets needed?}
With $\kappa=\infty$ (value iteration on the learned model, all other components kept) no task shows a significant difference (two sided, Holm; Table~\ref{tab:endpoints} in Appendix~\ref{app:uncertainty}): capture is identical on \NKinfIdentical{} deterministic tasks and within \NKinfMaxDiff{} on the others, the noise interval is $[\NKinfNoiseLo{},\NKinfNoiseHi{}]$ (worst seed \NKinfNoiseMin{} against \NNoiseFullMin{}), and the Van der Pol cost is lower (\NKinfVdpCost{} against \NMcaqVdpCostTen{} on the same ten seeds). The observed means also match with between 2{,}000 and 10{,}000 transitions (Table~\ref{tab:budget}), and $\kappa=\infty$ trains \NKinfTrainRatio{} times faster in two dimensions (median over tasks of the ratio of median training times). This is consistent with the data mass: the weights of each transition sum to one, so at most $N/\kappa=\NKinfDataCoeffs{}$ of the \NKinfCoeffs{} coefficients of the pendulum grid carry more data than model mass, and model targets dominate all others. The endpoints still differ in that the shrinkage toward the anchor vanishes only at $\kappa=\infty$. In our experiments the model end suffices.

\paragraph{Which component matters:}
Removing reanchoring causes a large capture loss at M4, as does removing the handoff on the cart pole, and the noise aware gain adds a small but consistent improvement (\NNoiseGainWins{} of \NNoiseGainSeeds{} seeds; Table~\ref{tab:ablation}). At $\kappa=10$ the anchor exact targets change capture by at most \NAEKtenMaxAbs{}, consistent with the empirical targets, which evaluate $V_\theta$ at the true successor and dominate near the origin where data are dense. At $\kappa=\infty$ they matter: without them capture falls to \NAEInfFriction{} on friction (Holm $p=\NAEInfFrictionP{}$) and \NAEInfDeadZoneZeros{} of 10 dead zone seeds capture nothing (\NAEInfDeadZone{}; Holm $p=\NAEInfDeadZoneP{}$ from a raw exact $\NAEInfDeadZoneRawP{}$, the smallest attainable with five ties), while on Van der Pol the handoff masks a greedy capture of \NAEInfVdpGreedy{}. The effect is one of precision: failed starts settle between \NAEOffsetLo{} and \NAEOffsetHi{} from the equilibrium (median per seed), and the cost changes by at most \NAECostChange{}\%. \MCAQ{} keeps $\kappa=10$ because it was fixed before the evaluation. Removing reanchoring also causes a large loss at $\kappa=\infty$ (\NReInfMfour{} without it at M4, $p$ \NReInfP{}). Each component does its work where its failure occurs and changes almost nothing elsewhere.

\paragraph{Does the method transfer to a new plant?} Before any run we froze a protocol for one plant from a new family (Appendix~\ref{app:heldout}): Khalil's magnetic levitation \citep{khalil2002nonlinear}, with gap, rate and coil current as states and the coil voltage between zero and twice its equilibrium value as input. The nominal model has the mass 20\% high and the force constant 20\% low, and the start box is the smallest candidate on which the saturated nominal LQR captures at most 0.6 of the starts, a choice made with LQR rollouts only. Both learners keep the cart pole settings, without calibration on the plant. \MCAQ{} captures \NHOMcaq{} on every seed (Table~\ref{tab:heldout}), against \NHOFbaq{} for \FBAQ{}, \NHOSac{} for SAC, \NHOSacHandoff{} for SAC with the \MCAQ{} handoff and \NHOLearnedLQR{} for the learned LQR gain, and it wins all four prespecified comparisons on every seed. No tested controller captures any of the \NHOMissed{} starts it misses. The handoff lifts SAC from \NHOSac{} to \NHOSacHandoff{}, so most of the SAC failure is precision near the equilibrium. Two results temper this. First, the components do not separate: $\kappa=\infty$, the arm without reanchoring and the greedy policy all capture \NHOKinf{}, since here the nominal gain already stabilizes the linearized plant ($\rho=\NHORho{}$). Second, the escape box bounds the coil current between \NHOCurrentLo{} and \NHOCurrentHi{}~A, and \NHOLQRCurrentEsc{} of the \NHOLQRFailed{} failures of the nominal LQR gain and \NHONMPCCurrentEsc{} of the \NHONMPCFailed{} failures of NMPC with the true model leave the box through the current, which neither controller sees. NMPC with the true, nominal and learned models captures \NHONMPCTrue{}, \NHONMPCNominal{} and \NHONMPCLearned{} of the 64 NMPC starts, against \NHOMcaqSixtyfour{} for \MCAQ{} (learned NMPC, Holm $p=\NHOpnmpc{}$); an NMPC with the current bound as a constraint was not part of the protocol and would likely do better. The method transfers to the new plant, but the evidence for its separate components does not.

\begin{table}[t]
\centering\small
\caption{Held out task: magnetic levitation with a wrong nominal model, protocol frozen before any run (10 seeds, 256 starts; mean capture at 400 steps with the worst seed in parentheses, and undiscounted cost). Differences are \MCAQ{} minus each method, paired by seed, with 95\% bootstrap intervals and one sided (two sided for $\kappa=\infty$) Wilcoxon tests, Holm over the four primary comparisons above the line and over the four secondary tests, three of which are below it. Nominal LQR is deterministic.}
\label{tab:heldout}
\resizebox{\textwidth}{!}{\input{tables/tab_heldout}}
\end{table}

\section{Limitations}\label{sec:limitations}

\paragraph{The certificate:} The check is sampled on the learned model and fails on the dead zone plant.

\paragraph{Process noise:} \MCAQ{} captures \NNoiseFull{} (\FBAQ{} \NNoiseFB{}, nominal LQR \NNoiseLQR{}). The learned check appears to be the bottleneck: the same gain with its region checked on the nominal linear model captures \NNoiseNominalRegion{} on every seed, near its designed \NNoiseStay{}, while the learned model fits the noise and passes only a tiny ellipsoid (median level \NNoiseRegion{}). The gain also uses the known noise level.

\paragraph{Scale of the grid:} The grid grows exponentially with the state dimension (cart pole median training \NCartTrainFull{}~s, \FBAQ{} \NCartTrainFB{}~s).

\paragraph{Scope of the evidence:} The study has two three state tasks, and only the noise condition is stochastic. NMPC is compared only on the mismatch levels and the held out plant, without the escape box as a constraint, SAC is untuned and its escape penalty may favor escaping over a long swing up, and neural model based RL is not compared.

\paragraph{Development on the same tasks:} The components were found on development seeds of these tasks (Appendix~\ref{app:history}); eight of ten tasks use the same pendulum. The held out plant addresses this for the method as a whole, but not for its separate components, which it does not exercise.

\section{Conclusion}\label{sec:conclusion}

Value iteration on a learned local model can stabilize low dimensional plants with bounded inputs from 20{,}000 transitions, but three parts of the anchored averager need care. The model targets must complete the coefficients the data miss, with the anchor evaluated exactly near the equilibrium; the anchor must be rebuilt from the learned linearization when the nominal model is wrong; and a local gain must settle what the greedy policy brings close. With these changes \MCAQ{} captured on average at least \NMinDeterministic{} of the starts on nine deterministic settings, and under model mismatch NMPC on the same learned model matched it at about \NTimeRatioCompiled{} times the online computation per step. On a magnetic levitation plant held out and frozen before any run, it captured every start that any tested controller captured. Under process noise it captured only \NNoiseFull{}, and its decrease check is sampled on the learned model rather than proved for the plant. The clearest open problem is a bound on the model error that would turn this check into a certificate, together with a check that is robust to process noise. Kernel averagers \citep{ormoneit2002kernelbased} that avoid the exponential grid are a natural next step.

\clearpage
\bibliography{References}
\bibliographystyle{rlj}

\clearpage
\appendix

\section{Proofs}\label{app:proofs}

\begin{proof}[Proof of Proposition~\ref{prop:contraction}]
Let $\delta=\|\theta-\theta'\|_\infty$. For any $x$ and $u$, $|Q_\theta(x,u)-Q_{\theta'}(x,u)|=|\sum_{j,k}\psi_j(x)\eta_k(u)(\theta_{jk}-\theta'_{jk})|\le\delta$, because the weights are nonnegative and sum to one. Since a minimum over a fixed set of inputs is nonexpansive in the sup norm, $|V_\theta(x)-V_{\theta'}(x)|\le\delta$ for every $x$. Hence the empirical targets satisfy $|y_i-y'_i|\le\gamma\delta$, because clipping is nonexpansive and escaped targets do not depend on $\theta$. The synthetic targets satisfy the same bound with either successor value: the interpolated value $\sum_{j'}\psi_{j'}(s)V_\theta(\xi_{j'})$ is a convex combination of nodal values, and the anchor exact value is $V_\theta(s)$ itself. Using \eqref{eq:mixed},
\begin{align}
  |(T\theta)_{jk}-(T\theta')_{jk}|&\le\frac{\sum_iw_{ijk}|y_i-y'_i|+\kappa|\tilde y_{jk}-\tilde y'_{jk}|}{W_{jk}+\kappa+\lambda_j}\le\frac{W_{jk}+\kappa}{W_{jk}+\kappa+\lambda_j}\,\gamma\delta\le\gamma\delta
\end{align}
since $Q_L$ does not depend on $\theta$ and $\lambda_j\ge0$. For $\kappa=\infty$ the right side of \eqref{eq:mixed} is $\tilde y_{jk}-Q_L(\xi_j,u_k)$, which satisfies the same bound. The fixed point and the geometric convergence follow from the Banach fixed point theorem.
\end{proof}

\begin{proof}[Proof of Proposition~\ref{prop:bias}]
Multilinear interpolation reproduces $1$, every $x_i$ and every product $x_ix_j$ with $i\ne j$ exactly, so the cross terms $2S_{ij}x_ix_j$ contribute no error. The term $x_i^2$ depends on $x_i$ alone, and along $[a_i,a_i+h]$ its interpolant at $a_i+\tau_ih$ is $(1-\tau_i)a_i^2+\tau_i(a_i+h)^2$; subtracting $(a_i+\tau_ih)^2$ gives $h^2\tau_i(1-\tau_i)$. Summing over $i$ gives \eqref{eq:bias}. In the cell $[0,h]^n$ we have $a=0$ and $h^2\tau_i(1-\tau_i)=x_i(h-x_i)$.
\end{proof}

\begin{proof}[Proof of Proposition~\ref{prop:capture}]
While $V_P(x_t)\le \beta$, the policy \eqref{eq:handoff} applies $\sat(-Kx_t)$, so $x_{t+1}=g_K(x_t)$. If $\beta_{\mathrm{in}}<V_P(x_t)\le \beta$, Assumption~\ref{as:decrease} gives $V_P(x_{t+1})\le qV_P(x_t)<\beta$. If $V_P(x_t)\le \beta_{\mathrm{in}}$, it gives $V_P(x_{t+1})\le L^2\beta_{\mathrm{in}}\le \beta$. Hence $\mathcal{E}_\beta$ is invariant, and by induction $V_P(x_t)\le \beta$ for all $t\ge t_0$. The same two cases with $\beta$ replaced by $\bar\beta=L^2\beta_{\mathrm{in}}\ge \beta_{\mathrm{in}}$ show that $\mathcal{E}_{\bar\beta}$ is invariant. While $V_P(x_t)>\beta_{\mathrm{in}}$, we have $V_P(x_t)\le q^{t-t_0}\beta$, so $V_P(x_t)\le \beta_{\mathrm{in}}\le\bar\beta$ for some $t\le t_0+\lceil\log(\beta_{\mathrm{in}}/\beta)/\log q\rceil$, and the state remains in $\mathcal{E}_{\bar\beta}$ afterwards. Finally, $\|x\|_2^2\le V_P(x)/\lambda_{\min}(P)$.
\end{proof}

\begin{proof}[Proof of Corollary~\ref{cor:model}]
For $x$ with $\beta'_{\mathrm{in}}<V_P(x)\le \beta$, the triangle inequality in $\|\cdot\|_P$ gives $\|g_K(x)\|_P\le\|\hat g_K(x)\|_P+\varepsilon\le\sqrt{q}\,\|x\|_P+\varepsilon$. Since $\|x\|_P>\varepsilon/(\sqrt{q'}-\sqrt{q})$, we have $\varepsilon<(\sqrt{q'}-\sqrt{q})\|x\|_P$, and therefore $\|g_K(x)\|_P<\sqrt{q'}\,\|x\|_P$. Squaring gives the claim.
\end{proof}

\section{Implementation Details}\label{app:implementation}

\begin{algorithm}[h]
\caption{One training run of \MCAQ{}}\label{alg:mcaq}
\KwIn{cost $(Q,R)$, bound $\bar u$, nominal $(A_0,B_0)$, grid, levels, $\kappa$, $\lambda_0$, $r_h$, rounds $=20$, per round $=1{,}000$}
Set $(A,B)\leftarrow(A_0,B_0)$, build $Q_L$ from \eqref{eq:anchor}, set $\theta\leftarrow0$\;
\For{each round}{
  Collect 1{,}000 transitions with the greedy policy of $Q_\theta$ plus Gaussian noise of standard deviation $\bar u/4$, a random level with probability $0.1$, and episodes of at most 200 steps from uniform starts\;
  Fit $d_0,d_1$ in \eqref{eq:model} on all transitions; predict $s_{jk}=\hat f(\xi_j,u_k)$ for all nodes and levels\;
  Compute $(\hat A,\hat B)$ by \eqref{eq:reanchor}; rebuild $K$ and $Q_L$\;
  \Repeat{$\max_{jk}|\theta^{\mathrm{new}}_{jk}-\theta_{jk}|<10^{-3}\bar V(1-\gamma)$}{
    Compute $y_i$ by \eqref{eq:target} and $\tilde y_{jk}$ by \eqref{eq:syn} with anchor exact values for $\|s_{jk}\|_\infty\le r_h$\;
    Update $\theta$ by \eqref{eq:mixed}\;
  }
}
Find $P$ and the largest $\beta$ that passes \eqref{eq:check}; deploy $\pi$ of \eqref{eq:handoff}\;
\end{algorithm}

\paragraph{Tasks:}
The Van der Pol oscillator has $\ddot x_1=-x_1+\mu(1-x_1^2)\dot x_1+u$ with $\mu=1$, forward Euler steps of $0.05$, $Q=I$, $R=0.01$ and $\bar x=4$. The cart pole has $\ddot\vartheta=(g/l)\sin\vartheta-(a/l)\cos\vartheta-b\dot\vartheta$ and $\dot v=a$ for the cart acceleration $a$ with $|a|\le\bar u=9.81$, $Q=\mathrm{diag}(1,0.1,0.1)$, starts in $[-1.5,1.5]\times[-3,3]\times[-1.5,1.5]$, with $l=1$, $b=0.1$, semi implicit Euler steps of $0.05$, $R=0.01$ and $\bar x=6$; the cart position does not enter the dynamics and is dropped. All pendulum tasks use $R=0.01$ and $\bar x=6$.

\paragraph{Model:}
The local model uses the 48 nearest training states in coordinates divided by the half widths of the start box, a Gaussian kernel with bandwidth equal to the larger of $0.05$ and half the distance to the 48th neighbor, the local design $[1,(x-z)/\mathrm{scale},u/\bar u]$, and a ridge of $10^{-3}$ times the total kernel weight on every term except the intercept, which gets $10^{-6}$ of it. If the learned linearization has no stabilizing Riccati solution, reanchoring keeps the previous anchor. Model successors outside $\|s\|_\infty\le\bar x$ count as escaped. With $\kappa=10$ every input segment has at least the pseudocount as support, so the minimization in \MCAQ{} ranges over all of $\mathcal{U}$.

\paragraph{Fitting:}
The fixed point iteration stops when the largest coefficient change falls below $10^{-3}\bar V(1-\gamma)$, with $\bar V=(\bar x^2\,\mathrm{tr}\,Q+R\bar u^2)/0.01$, and is warm started from the previous round, with at most 4{,}000 sweeps. Both learners restrict the minimization over inputs to segments whose end levels carry an interpolated data mass of at least $5\times10^{-6}N$, and are unrestricted where none does. For the cart pole the shrinkage radius is $r=0.773$, the distance from the origin to the nearest start of a $15\times15\times15$ grid on the start box that the saturated undiscounted LQR gain does not capture; it is the same for both learners. This calibration rolls out 3{,}375 starts for up to 400 steps on the nominal nonlinear model, which on the cart pole is the plant, outside the $N$ counted transitions. The anchor exact radius is $r_h=4h=1$; successors within it are searched among nodes with $\|\xi\|_\infty\le3r_h$, which contains all of them, since one step changes each coordinate by less than 1.1.

\paragraph{Handoff:}
The level $\beta$ is found by 30 bisection steps on a logarithmic scale between $\beta_{\mathrm{in}}$ and the largest level whose ellipsoid lies in the start box; on the cart pole this cap sets the level on every seed. Samples are drawn uniformly in the unit ball and on its boundary and mapped to $\mathcal{E}_\beta$ by the Cholesky factor of $P$. The noise aware gain was designed on the nominal linear model with the known noise level and validated on separate starts before the study, and is the same for every seed.

\paragraph{Evaluation:}
Each policy is rolled out for 1{,}000 steps from the 256 starts, and a state that escapes is frozen with input 0; capture and cost at 400 steps are computed on the prefix. Mean capture at 1{,}000 steps differs from mean capture at 400 steps by at most \NCapThousandGap{} for the deployed policy of every task and arm; auxiliary greedy policies can differ more.

\paragraph{Compute:} Every training run used one thread on a shared workstation with 32 cores. The median training time was \NPendTrainFull{}~s for \MCAQ{} and \NPendTrainFB{}~s for \FBAQ{} on the nominal pendulum, and \NCartTrainFull{}~s and \NCartTrainFB{}~s on the cart pole. The machine was shared with other jobs, so wall times are indicative only.

\begin{figure}[h]
\centering
\includegraphics[width=\textwidth]{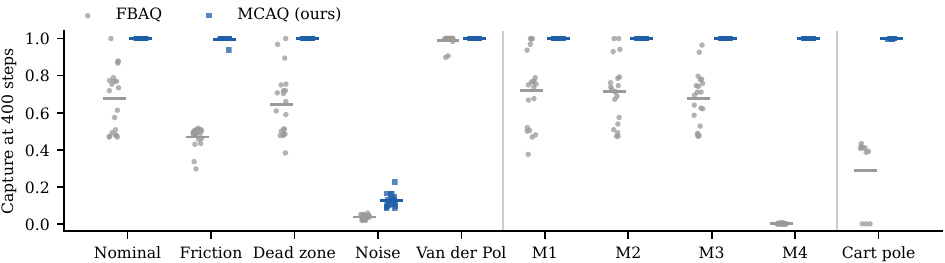}
\caption{Capture at 400 steps for every training seed (dots) and their mean (horizontal lines).}
\label{fig:capture}
\end{figure}

\paragraph{Baselines and timing:} SAC uses the defaults of Stable Baselines3 (learning starts after 1{,}000 steps), the reward $-c/10$, a penalty of 100 at escape, and the episodes of the learners. The timing uses the first five seeds at M4, four starts and 100 steps each. Both NMPC versions use the learned model through its coefficients at the grid nodes, bilinearly interpolated, as in the model targets. The compiled NMPC solves the same problem as the NMPC of Table~\ref{tab:mismatch} in multiple shooting form with IPOPT and exact derivatives, as C code, with one solve per step warm started from the previous solution; it captures \NCompiledCapture{} of the 64 starts.

\section{Model Error Envelope}\label{app:envelope}

For each of the first five seeds, five fold cross validated one step errors of the learned model give the empirical threshold $e_{0.9}$, their 90\% quantile. With adaptively collected data this is not a conformal coverage guarantee \citep{angelopoulos2023conformal}; we report only its observed coverage. On the dead zone an input affine model cannot represent the discontinuity of the input, so the threshold fails even on visited pairs. Table~\ref{tab:envelope} reports how often the error of the full data model against the true plant is below $e_{0.9}$ on (i) up to 4{,}000 state and input pairs visited by the deployed policy, (ii) grid nodes and levels within the support of the data, and (iii) grid nodes and levels outside it. A node is in the support if its distance to the nearest training state, in the scaled coordinates of the model, is at most three times the 99\% quantile of the distances between training states and their nearest neighbors.

\begin{table}[h]
\centering\small
\caption{Empirical threshold $e_{0.9}$ (90\% quantile of the cross validated one step errors, mean over five seeds) and its observed coverage against the true plant: high on visited pairs except on the dead zone, low on unvisited nodes.}
\label{tab:envelope}
\resizebox{\textwidth}{!}{\input{tables/tab_envelope}}
\end{table}

\paragraph{Post hoc decrease check on the plant:} For each of the \NPlantRuns{} deterministic runs with a nonempty region, $2\times10^5$ states sampled in $\mathcal{E}_\beta$ are mapped by the true plant under $\sat(-Kx)$. The decrease rate is at most \NPlantQmax{} on every task except the dead zone (friction has no nonempty region), where it fails in all \NPlantDZRuns{} runs: where $|Kx|$ is below the dead zone, $V_P$ grows by up to a factor \NPlantDZGrowth{} at states up to \NPlantDZRadius{} from the origin.

\section{Additional Uncertainty Estimates}\label{app:uncertainty}
Table~\ref{tab:budget} gives the reduced budget results of Section~\ref{sec:results} with intervals, and Table~\ref{tab:endpoints} the paired differences between the two pseudocount endpoints.
\begin{table}[h]
\centering\small
\caption{Capture means and 95\% percentile bootstrap intervals over ten training seeds per cell, at reduced counted transition budgets. The bootstrap conditions on the same 256 evaluation starts; a degenerate interval at 1 does not imply certain capture on new starts. All cells use the deployed policy. The model only arm was added after the main study.}
\label{tab:budget}
\resizebox{\textwidth}{!}{\input{tables/tab_budget_uncertainty}}
\end{table}
\begin{table}[h]
\centering\small
\caption{Finite minus infinite pseudocount capture differences on ten paired training seeds per setting, with 95\% percentile bootstrap intervals. Intervals condition on the shared 256 evaluation starts. All Holm corrected two sided tests have $p=1$; this does not establish equivalence.}
\label{tab:endpoints}
\input{tables/tab_endpoints}
\end{table}

Table~\ref{tab:arms} gives per arm uncertainty for the capture and cost means in the main comparison. These 95\% percentile bootstrap intervals use 10{,}000 resamples of training seeds, random seed 20261116, conditional on the evaluation starts. They are descriptive intervals, without a simultaneous coverage correction. Near capture ceilings, a seed bootstrap can be degenerate; it does not establish population capture probability one. Timing medians and 95th percentiles describe the measured steps on the shared machine; no confidence interval or general hardware speedup is claimed. The code supplement provides every run and regenerates these additional tables with \texttt{experiments/rlj\_uncertainty.py}.
\begin{table}[ht]
\centering\small
\caption{Per arm capture and cost means with 95\% seed bootstrap intervals at $N=20{,}000$. MCAQ and FBAQ have 20 seeds except cart pole (10); the model only endpoint has 10. Capture uses the deployed policy and cost is undiscounted over 400 steps.}
\label{tab:arms}
\resizebox{\textwidth}{!}{\input{tables/tab_arm_uncertainty}}
\end{table}

\section{Held Out Protocol}\label{app:heldout}

The protocol was written into the code supplement (\texttt{experiments/run\_heldout.py}, frozen copy in \texttt{results/heldout/PROTOCOL.txt}) before any learner or baseline run; a smoke test on a development seed only checked the code. The plant \citep{khalil2002nonlinear} is
\begin{equation}
  \dot y=w,\qquad \dot w=g-\frac{k}{m}w-\frac{L_0 a i^2}{2m(a+y)^2},\qquad \dot i=\frac{-R_c i+L_0 a w i/(a+y)^2+v}{L_1+L_0 a/(a+y)}
\end{equation}
with $m=0.1$, $k=0.001$, $g=9.81$, $a=0.05$, $L_0=0.01$, $L_1=0.02$ and $R_c=1$. The state is scaled about the equilibrium gap $0.05$~m as $z=((y-0.05)/0.01,\,w/0.1,\,i-i_0)$, and one transition is one fourth order Runge Kutta step of $0.01$~s, about the per step instability of the pendulum. The input is $u=v-v_0$ with $|u|\le v_0=R_c i_0$, and $Q=\mathrm{diag}(1,0.1,0.1)$, $R=0.01$ and $\bar x=4$. The nominal model uses $m=0.12$ and $L_0=0.008$ and is linearized at the true equilibrium. The candidate start boxes had half widths 1.5, 2, 2.5, 3 and 3.5, and $[-3,3]^3$ is the smallest on which the saturated nominal LQR captures at most 0.6 (\NHONomLQR{}). The learners use the cart pole spacing $0.25$ on the escape box, 21 levels, $\kappa=10$, $r_h=1$ and $r=0.5$. SAC with the \MCAQ{} handoff applies, inside the checked ellipsoid of the \MCAQ{} run with the same seed, its saturated reanchored gain, and the SAC policy outside. The NMPC baselines use horizon 60 and the solver of the mismatch study, with the input derivative taken at the planned input because a Runge Kutta step is not affine in the input. The secondary tests compare \MCAQ{} with $\kappa=\infty$ (two sided), without reanchoring and without the handoff (one sided), and with learned NMPC on the 64 starts (two sided). The analysis of the missed starts and of the coordinate that leaves the escape box was added after the runs. The runs were interrupted once and resumed; every job is deterministic, and jobs without a stored result were run from the start.

\section{Development History}\label{app:history}

The method was not designed in one step. Earlier studies on development seeds, disjoint from the evaluation seeds of this paper, tested the model completed averager at several pseudocounts. Those studies first attributed its near equilibrium failures to the choice of $\kappa$. A later diagnosis showed that the failures came from the interpolation bias of Proposition~\ref{prop:bias}: with anchor exact targets, pure model iteration captured every start on friction, dead zone and Van der Pol on the development seeds. Learned reanchoring was then introduced for the destabilizing mismatch, and the handoff after the greedy policy on the cart pole reached the neighborhood of the origin without settling; the cause was not isolated. The method, the seeds, the evaluation starts and the analysis were then fixed before any run on the evaluation seeds, and all 450 runs completed. The $\kappa=0$ ablation (90 runs), the $\kappa=\infty$ arm (100 runs) and its anchor exact and reanchoring ablations (40 runs), the learned NMPC, the learned LQR, SAC, the budget study, the post hoc plant check and the timing were added after this study, on the same evaluation seeds. Three outcomes differ from what we expected, and all are reported above: the improvement over \FBAQ{} is not significant on Van der Pol, the anchor exact targets are not necessary at $\kappa=10$, and value iteration on the learned model alone shows no significant difference from $\kappa=10$ on any task.

\end{document}

%% file: tables/numbers.tex
\newcommand{\NAEInfDeadZone}{0.500}
\newcommand{\NAEInfDeadZoneP}{0.062}
\newcommand{\NAEInfDeadZoneRawP}{0.031}
\newcommand{\NAEInfDeadZoneZeros}{5}
\newcommand{\NAEInfFriction}{0.555}
\newcommand{\NAEInfFrictionP}{0.023}

\newcommand{\NAEInfVdpGreedy}{0.292}

\newcommand{\NAdaptiveMfour}{0.766}
\newcommand{\NBudgetFbaqMaxonezerok}{0.500}

\newcommand{\NBudgetMcaqMintwok}{0.979}

\newcommand{\NCartFB}{0.286}
\newcommand{\NCartFull}{0.999}

\newcommand{\NCartInfGreedy}{0.000}
\newcommand{\NCartLQR}{0.465}
\newcommand{\NCartPlain}{0.000}
\newcommand{\NCartTrainFB}{107}
\newcommand{\NCartTrainFull}{2{,}379}
\newcommand{\NCompiledCapture}{1.000}

\newcommand{\NDeadzoneCoverage}{0.42}
\newcommand{\NFrictionFull}{0.997}
\newcommand{\NFrictionRegion}{9.4\times10^{-5}}
\newcommand{\NKinfCoeffs}{176{,}085}
\newcommand{\NKinfDataCoeffs}{2{,}000}

\newcommand{\NKinfIdentical}{7}
\newcommand{\NKinfMaxDiff}{0.006}

\newcommand{\NKinfNoiseHi}{0.048}
\newcommand{\NKinfNoiseLo}{-0.086}
\newcommand{\NKinfNoiseMin}{0.012}

\newcommand{\NKinfTrainRatio}{2.0}
\newcommand{\NKinfVdpCost}{183}
\newcommand{\NKzeroMax}{0.495}
\newcommand{\NLearnedLQRMax}{0.543}
\newcommand{\NLearnedLQRMfour}{0.543}

\newcommand{\NMcaqVdpCostTen}{209}

\newcommand{\NMfourNoReanchor}{0.011}
\newcommand{\NMinDeterministic}{0.997}
\newcommand{\NModelTargetsOf}{9}

\newcommand{\NNoiseFB}{0.037}
\newcommand{\NNoiseFull}{0.124}
\newcommand{\NNoiseFullMin}{0.086}
\newcommand{\NNoiseLQR}{0.020}
\newcommand{\NNoiseNominalRegion}{0.512}

\newcommand{\NNoiseRegion}{0.0023}

\newcommand{\NNoiseStay}{0.505}

\newcommand{\NPendTrainFB}{44}
\newcommand{\NPendTrainFull}{74}
\newcommand{\NPlantDZGrowth}{1.37}
\newcommand{\NPlantDZRadius}{0.27}
\newcommand{\NPlantDZRuns}{13}
\newcommand{\NPlantQmax}{0.974}
\newcommand{\NPlantRuns}{138}
\newcommand{\NReInfMfour}{0.000}
\newcommand{\NReInfP}{$<10^{-3}$}

\newcommand{\NRhoMfour}{1.025}
\newcommand{\NSACBig}{0.547}
\newcommand{\NSACBigCost}{389}
\newcommand{\NSACBigMax}{1.000}
\newcommand{\NSACBigMin}{0.000}
\newcommand{\NSACMax}{0.481}

\newcommand{\NTimeMCAQ}{0.102}
\newcommand{\NTimeNMPC}{107}
\newcommand{\NTimeNMPCCompiled}{3.8}

\newcommand{\NTimeRatioCompiled}{40}
\newcommand{\NTrueNMPC}{1.000}
\newcommand{\NVdpDiff}{0.011}
\newcommand{\NVdpFB}{0.989}

%% file: tables/numbers_rlj.tex
\newcommand{\NAECostChange}{1}
\newcommand{\NAEKtenMaxAbs}{0.006}
\newcommand{\NAEOffsetHi}{0.060}
\newcommand{\NAEOffsetLo}{0.050}
\newcommand{\NBudgetMfourTwok}{0.979}
\newcommand{\NBudgetMfourTwokHi}{1.000}
\newcommand{\NBudgetMfourTwokLo}{0.938}
\newcommand{\NCapThousandGap}{0.04}
\newcommand{\NCartFBEscapes}{1{,}515}
\newcommand{\NCartFBRollouts}{2{,}560}
\newcommand{\NCartFBTailHi}{8.3}
\newcommand{\NCartFBTailLo}{7.0}
\newcommand{\NCartGreedyTailHi}{0.83}
\newcommand{\NCartGreedyTailLo}{0.54}
\newcommand{\NCoverInSupportHi}{0.73}
\newcommand{\NCoverInSupportLo}{0.40}
\newcommand{\NNoiseGainSeeds}{20}
\newcommand{\NNoiseGainWins}{19}
\newcommand{\NNominalMPCMoneMtwo}{0.484}
\newcommand{\NPlantAboveQ}{75}
\newcommand{\NPlantLtwoMax}{0.95}
\newcommand{\NPlantMaxExcess}{0.004}
\newcommand{\NPlantNonemptyOther}{125}
\newcommand{\NThreeCostHi}{189}
\newcommand{\NThreeCostLo}{161}
\newcommand{\NThreeFbaqHi}{0.674}
\newcommand{\NThreeFbaqLo}{0.469}
\newcommand{\NThreeMcaqWorst}{0.938}
\newcommand{\NTimeMCAQPninetyfive}{0.108}
\newcommand{\NTimeNMPCCompiledPninetyfive}{78.9}
\newcommand{\NTimeSteps}{2{,}000}

%% file: tables/numbers_heldout.tex
\newcommand{\NHOBaselineMax}{0.873}
\newcommand{\NHOCurrentHi}{10.3}
\newcommand{\NHOCurrentLo}{2.3}
\newcommand{\NHOFbaq}{0.599}

\newcommand{\NHOKinf}{0.969}
\newcommand{\NHOLQRCurrentEsc}{103}
\newcommand{\NHOLQRFailed}{105}
\newcommand{\NHOLearnedLQR}{0.627}
\newcommand{\NHOMcaq}{0.969}

\newcommand{\NHOMcaqSixtyfour}{0.922}
\newcommand{\NHOMissed}{8}
\newcommand{\NHONMPCCurrentEsc}{32}

\newcommand{\NHONMPCFailed}{33}
\newcommand{\NHONMPCLearned}{0.500}
\newcommand{\NHONMPCNominal}{0.000}
\newcommand{\NHONMPCTrue}{0.484}

\newcommand{\NHONomLQR}{0.590}
\newcommand{\NHORho}{0.840}
\newcommand{\NHOSac}{0.000}
\newcommand{\NHOSacHandoff}{0.873}

\newcommand{\NHOpnmpc}{0.008}

%% file: figures/pipeline.tex
\begin{figure}[t]
\centering
\resizebox{\textwidth}{!}{%
\begin{tikzpicture}[font=\footnotesize,
  box/.style={draw, rounded corners=2pt, align=center, minimum height=10mm, minimum width=27mm, inner sep=3pt, fill=white},
  arr/.style={-{Stealth[length=2mm]}, thick}]
  \node[box] (data) at (0,0) {Transitions\\$(x_i,u_i,c_i,x_i^+)$};
  \node[box] (model) at (3.7,0) {Local input affine\\model $\hat f$ \eqref{eq:model}};
  \node[box] (anchor) at (7.4,0) {Reanchor $(\hat A,\hat B)$\\$K$ and $Q_L$ \eqref{eq:reanchor}};
  \node[box] (check) at (11.1,0) {Decrease check\\on $\hat f_0$ \eqref{eq:check}};
  \node[box] (emp) at (0,-1.9) {Empirical\\targets $y_i$ \eqref{eq:target}};
  \node[box] (syn) at (3.7,-1.9) {Model targets $\tilde y_{jk}$,\\anchor exact near 0};
  \node[box] (fit) at (7.4,-1.9) {Averager with\\pseudocount $\kappa$ \eqref{eq:mixed}};
  \node[box] (dep) at (11.1,-1.9) {Policy: $\sat(-Kx)$ in $\mathcal{E}_\beta$,\\greedy outside \eqref{eq:handoff}};
  \draw[arr] (data) -- (model);
  \draw[arr] (model) -- (anchor);
  \draw[arr] (anchor) -- (check);
  \draw[arr] (data) -- (emp);
  \draw[arr] (model) -- (syn);
  \draw[arr] (anchor) -- (fit);
  \draw[arr] (check) -- (dep);
  \draw[arr] (syn) -- (fit);
  \draw[arr] (emp.south) -- ++(0,-0.3) -| ([xshift=-4mm]fit.south);
  \draw[arr] (fit) -- (dep);
  \draw[arr, dashed] (dep.south) -- ++(0,-0.75) -| node[pos=0.25, below] {next round: greedy exploration with $Q_\theta$} ([xshift=-6mm]data.west) -- (data.west);
\end{tikzpicture}}
\caption{\MCAQ{}: one learned local model completes the averager with one Bellman target per coefficient, supplies the linearization of the anchor, and is the model on which the terminal region is checked once, after the last round.}
\label{fig:pipeline}
\end{figure}

%% file: tables/tab_main.tex
\begin{tabular}{lcccccccc}
\toprule
Task & MCAQ (ours) $\uparrow$ & FBAQ $\uparrow$ & Difference [95\% CI] & $\kappa{=}0^\ddagger$ & $\kappa{=}\infty^\ddagger$ & SAC$^\S$ & LQR$^\ast$ & Cost$^\P$ \\
\midrule
Nominal & \textbf{1.000} (1.000) & 0.674 (0.469) & $0.326$ $[0.254, 0.399]$ & 0.478 & 1.000 & 0.297 & 0.543/0.543 & 161/1{,}006 \\
Friction & \textbf{0.997} (0.938) & 0.469 (0.297) & $0.528$ $[0.504, 0.556]$ & 0.428 & 1.000 & 0.289 & 0.527/0.527 & 189/1{,}461 \\
Dead zone & \textbf{1.000} (1.000) & 0.645 (0.383) & $0.355$ $[0.280, 0.427]$ & 0.493 & 1.000 & 0.384 & 0.543/0.543 & 163/1{,}083 \\
Noise & \textbf{0.124} (0.086) & 0.037 (0.020) & $0.087$ $[0.072, 0.103]$ & n/a & 0.139 & 0.043 & 0.020/0.025 & 164/1{,}088 \\
Van der Pol & 1.000 (1.000) & 0.989 (0.898) & $0.011$ $[0.000, 0.025]$ & 0.069 & 1.000 & 0.481 & 0.457/0.457 & 208/226 \\
\midrule
M1 & \textbf{1.000} (1.000) & 0.721 (0.375) & $0.279$ $[0.197, 0.362]$ & 0.495 & 1.000 & 0.297 & 0.543/0.543 & 161/898 \\
M2 & \textbf{1.000} (1.000) & 0.713 (0.473) & $0.287$ $[0.213, 0.357]$ & 0.484 & 1.000 & 0.297 & 0.543/0.543 & 161/930 \\
M3 & \textbf{1.000} (1.000) & 0.676 (0.473) & $0.324$ $[0.263, 0.382]$ & 0.484 & 1.000 & 0.297 & 0.543/0.543 & 161/1{,}007 \\
M4 & \textbf{1.000} (1.000) & 0.001 (0.000) & $0.999$ $[0.998, 1.000]$ & 0.479 & 1.000 & 0.297 & 0.000/0.543 & 161/425 \\
\midrule
Cart pole & \textbf{0.999} (0.996) & 0.286 (0.000) & $0.713$ $[0.596, 0.836]$ & 0.416 & 1.000 & 0.000 & 0.465/0.465 & 281/3{,}666 \\
\bottomrule
\end{tabular}

%% file: tables/tab_mismatch.tex
\begin{tabular}{lcccccccc}
\toprule
Level & $\rho(A{-}BK_{\mathrm{nom}})$ & NMPC & Offset free & Adaptive & Learned LQR$^\ast$ & Learned NMPC$^\dagger$ & MCAQ (ours) & No reanchoring \\
\midrule
M1 & 0.886 & 0.484 & 0.484 & 1.000 & 0.484 & 1.000 & 1.000 & 1.000 \\
M2 & 0.890 & 0.484 & 0.484 & 1.000 & 0.484 & 1.000 & 1.000 & 1.000 \\
M3 & 0.872 & 1.000 & 1.000 & 1.000 & 0.484 & 0.999 & 1.000 & 1.000 \\
M4 & 1.025 & 0.000 & 0.016 & 0.766 & 0.484 & 1.000 & 1.000 & 0.025 \\
\bottomrule
\end{tabular}

%% file: tables/tab_ablation.tex
\begin{tabular}{llcccccc}
\toprule
Component removed & Task & $n$ & With $\uparrow$ & Without & Difference [95\% CI] & Holm $p$ & Significant loss \\
\midrule
Learned reanchoring & Mismatch M4 & 10 & 1.000 & 0.011 & $0.989$ $[0.980, 0.996]$ & 0.005 & yes \\
Terminal handoff & Cart pole & 10 & 0.999 & 0.000 & $0.999$ $[0.998, 1.000]$ & 0.005 & yes \\
Noise aware gain & Process noise & 20 & 0.124 & 0.078 & $0.046$ $[0.038, 0.053]$ & $<10^{-3}$ & yes \\
Anchor exact, $\kappa=10$ & Coulomb friction & 10 & 0.994 & 1.000 & $-0.006$ $[-0.019, 0.001]$ & 1.000 & no \\
Anchor exact, $\kappa=10$ & Input dead zone & 10 & 1.000 & 1.000 & $0.000$ $[0.000, 0.000]$ & 1.000 & no \\
Anchor exact, $\kappa=10$ & Van der Pol & 10 & 1.000 & 1.000 & $0.000$ $[0.000, 0.000]$ & 1.000 & no \\
\midrule
Anchor exact, $\kappa=\infty$ & Coulomb friction & 10 & 1.000 & 0.555 & $0.445$ $[0.235, 0.655]$ & 0.023 & yes \\
Anchor exact, $\kappa=\infty$ & Input dead zone & 10 & 1.000 & 0.500 & $0.500$ $[0.200, 0.800]$ & 0.062 & no \\
Anchor exact, $\kappa=\infty$ & Van der Pol & 10 & 1.000 & 1.000 & $0.000$ $[0.000, 0.000]$ & 1.000 & no \\
Reanchoring, $\kappa=\infty$ & Mismatch M4 & 10 & 1.000 & 0.000 & $1.000$ $[1.000, 1.000]$ & $<10^{-3}$ & yes \\
\bottomrule
\end{tabular}

%% file: tables/tab_heldout.tex
\begin{tabular}{lcccc}
\toprule
Method & Capture & Cost & \MCAQ{} minus method [95\% CI] & Holm $p$ \\
\midrule
\MCAQ{} (ours) & 0.969 (0.969) & 249 & n/a & n/a \\
\FBAQ{} & 0.599 & 1{,}196 & $0.370$ $[0.293, 0.509]$ & 0.004 \\
SAC & 0.000 & 540 & $0.969$ $[0.969, 0.969]$ & 0.004 \\
SAC with the \MCAQ{} handoff & 0.873 & 440 & $0.096$ $[0.024, 0.194]$ & 0.004 \\
Learned LQR & 0.627 & 1{,}259 & $0.342$ $[0.332, 0.350]$ & 0.004 \\
Nominal LQR & 0.590 & 1{,}326 & n/a & n/a \\
\midrule
$\kappa=\infty$ & 0.969 & 249 & $0.000$ $[0.000, 0.000]$ & 1.000 \\
No reanchoring & 0.969 & 249 & $0.000$ $[0.000, 0.000]$ & 1.000 \\
No handoff (greedy) & 0.969 & 249 & $0.000$ $[0.000, 0.000]$ & 1.000 \\
\bottomrule
\end{tabular}

%% file: tables/tab_envelope.tex
\begin{tabular}{lcccc}
\toprule
Task & $e_{0.9}$ & Coverage, visited pairs & Coverage, nodes in support & Coverage, nodes out of support \\
\midrule
Pendulum, nominal & 0.0099 & 0.99 & 0.59 & 0.04 \\
Pendulum, Coulomb friction & 0.0116 & 0.99 & 0.59 & 0.04 \\
Pendulum, input dead zone & 0.0165 & 0.42 & 0.73 & 0.05 \\
Van der Pol & 0.0020 & 0.98 & 0.40 & 0.01 \\
Mismatch M1 & 0.0099 & 0.99 & 0.60 & 0.03 \\
Mismatch M2 & 0.0100 & 0.99 & 0.60 & 0.03 \\
Mismatch M3 & 0.0099 & 0.99 & 0.60 & 0.03 \\
Mismatch M4 & 0.0123 & 0.99 & 0.58 & 0.04 \\
\bottomrule
\end{tabular}

%% file: tables/tab_budget_uncertainty.tex
\begin{tabular}{llccc}
\toprule
Setting & Arm & $N=2{,}000$ & $N=5{,}000$ & $N=10{,}000$ \\
\midrule
Nominal & MCAQ & 1.000 [1.000, 1.000] & 1.000 [1.000, 1.000] & 1.000 [1.000, 1.000] \\
Nominal & FBAQ & 0.527 [0.521, 0.534] & 0.508 [0.497, 0.520] & 0.497 [0.486, 0.508] \\
Nominal & $\kappa=\infty$ & 1.000 [1.000, 1.000] & 1.000 [1.000, 1.000] & 1.000 [1.000, 1.000] \\
Dead zone & MCAQ & 1.000 [1.000, 1.000] & 1.000 [1.000, 1.000] & 1.000 [1.000, 1.000] \\
Dead zone & FBAQ & 0.527 [0.521, 0.534] & 0.509 [0.499, 0.519] & 0.500 [0.483, 0.518] \\
Dead zone & $\kappa=\infty$ & 1.000 [1.000, 1.000] & 1.000 [1.000, 1.000] & 1.000 [1.000, 1.000] \\
Van der Pol & MCAQ & 1.000 [1.000, 1.000] & 1.000 [1.000, 1.000] & 1.000 [1.000, 1.000] \\
Van der Pol & FBAQ & 0.126 [0.098, 0.155] & 0.084 [0.069, 0.100] & 0.097 [0.080, 0.116] \\
Van der Pol & $\kappa=\infty$ & 1.000 [1.000, 1.000] & 1.000 [1.000, 1.000] & 1.000 [1.000, 1.000] \\
M4 & MCAQ & 0.979 [0.938, 1.000] & 1.000 [1.000, 1.000] & 1.000 [1.000, 1.000] \\
M4 & FBAQ & 0.000 [0.000, 0.000] & 0.058 [0.001, 0.134] & 0.220 [0.095, 0.343] \\
M4 & $\kappa=\infty$ & 0.979 [0.938, 1.000] & 1.000 [1.000, 1.000] & 1.000 [1.000, 1.000] \\
\bottomrule
\end{tabular}

%% file: tables/tab_endpoints.tex
\begin{tabular}{lrr}
\toprule
Setting & Mean difference & 95\% interval \\
\midrule
Nominal & $0.000$ & $[0.000, 0.000]$ \\
Friction & $-0.006$ & $[-0.019, 0.000]$ \\
Dead zone & $0.000$ & $[0.000, 0.000]$ \\
Noise & $-0.016$ & $[-0.086, 0.048]$ \\
Van der Pol & $0.000$ & $[0.000, 0.000]$ \\
M1 & $0.000$ & $[0.000, 0.000]$ \\
M2 & $0.000$ & $[0.000, 0.000]$ \\
M3 & $0.000$ & $[0.000, 0.000]$ \\
M4 & $0.000$ & $[0.000, 0.000]$ \\
Cart pole & $-0.001$ & $[-0.002, 0.001]$ \\
\bottomrule
\end{tabular}

%% file: tables/tab_arm_uncertainty.tex
\begin{tabular}{llrcc}
\toprule
Setting & Arm & $n$ & Capture [95\% CI] & Cost [95\% CI] \\
\midrule
Nominal & MCAQ & 20 & 1.000 [1.000, 1.000] & 161.181 [160.864, 161.518] \\
Nominal & FBAQ & 20 & 0.674 [0.603, 0.746] & 1006.210 [833.718, 1179.631] \\
Nominal & $\kappa=\infty$ & 10 & 1.000 [1.000, 1.000] & 161.649 [161.456, 161.839] \\
Friction & MCAQ & 20 & 0.997 [0.991, 1.000] & 189.376 [180.999, 203.377] \\
Friction & FBAQ & 20 & 0.469 [0.442, 0.491] & 1460.550 [1437.858, 1482.334] \\
Friction & $\kappa=\infty$ & 10 & 1.000 [1.000, 1.000] & 180.391 [180.212, 180.585] \\
Dead zone & MCAQ & 20 & 1.000 [1.000, 1.000] & 163.045 [162.840, 163.240] \\
Dead zone & FBAQ & 20 & 0.645 [0.574, 0.721] & 1083.458 [906.522, 1250.011] \\
Dead zone & $\kappa=\infty$ & 10 & 1.000 [1.000, 1.000] & 163.619 [163.396, 163.826] \\
Noise & MCAQ & 20 & 0.124 [0.110, 0.140] & 163.842 [163.419, 164.257] \\
Noise & FBAQ & 20 & 0.037 [0.032, 0.042] & 1087.849 [976.979, 1203.804] \\
Noise & $\kappa=\infty$ & 10 & 0.139 [0.079, 0.206] & 163.655 [163.491, 163.837] \\
Van der Pol & MCAQ & 20 & 1.000 [1.000, 1.000] & 208.235 [206.454, 210.128] \\
Van der Pol & FBAQ & 20 & 0.989 [0.975, 1.000] & 225.831 [214.543, 238.265] \\
Van der Pol & $\kappa=\infty$ & 10 & 1.000 [1.000, 1.000] & 183.313 [183.057, 183.598] \\
M1 & MCAQ & 20 & 1.000 [1.000, 1.000] & 161.146 [160.863, 161.443] \\
M1 & FBAQ & 20 & 0.721 [0.638, 0.806] & 898.206 [702.538, 1085.448] \\
M1 & $\kappa=\infty$ & 10 & 1.000 [1.000, 1.000] & 161.723 [161.549, 161.879] \\
M2 & MCAQ & 20 & 1.000 [1.000, 1.000] & 160.952 [160.660, 161.279] \\
M2 & FBAQ & 20 & 0.713 [0.641, 0.785] & 929.921 [756.872, 1095.453] \\
M2 & $\kappa=\infty$ & 10 & 1.000 [1.000, 1.000] & 161.790 [161.613, 161.961] \\
M3 & MCAQ & 20 & 1.000 [1.000, 1.000] & 161.052 [160.739, 161.419] \\
M3 & FBAQ & 20 & 0.676 [0.615, 0.738] & 1007.198 [869.811, 1149.683] \\
M3 & $\kappa=\infty$ & 10 & 1.000 [1.000, 1.000] & 161.786 [161.581, 161.984] \\
M4 & MCAQ & 20 & 1.000 [1.000, 1.000] & 161.320 [161.060, 161.607] \\
M4 & FBAQ & 20 & 0.001 [0.000, 0.002] & 424.862 [340.046, 526.405] \\
M4 & $\kappa=\infty$ & 10 & 1.000 [1.000, 1.000] & 161.026 [160.901, 161.162] \\
Cart pole & MCAQ & 10 & 0.999 [0.998, 1.000] & 281.393 [273.470, 289.622] \\
Cart pole & FBAQ & 10 & 0.286 [0.162, 0.401] & 3666.073 [3383.014, 3976.873] \\
Cart pole & $\kappa=\infty$ & 10 & 1.000 [0.999, 1.000] & 270.520 [265.612, 276.173] \\
\bottomrule
\end{tabular}